\documentclass[letterpaper, 10 pt, conference]{ieeeconf}  
\IEEEoverridecommandlockouts 
\title{\LARGE \bf
AoII-Based Persistent Monitoring for Unmanned Surface Vehicles in Spatiotemporal 
Fields \vspace{-3mm}

\thanks{{\footnotesize{R. Andigani, Y. Li, I. Collado-Gonzalez, D. Storch, and B. Englot are with Stevens Institute of Technology, Hoboken, NJ, USA, \{\texttt{randigan}, \texttt{yli21}, \texttt{icollado}, \texttt{dstorch}, \texttt{benglot}\}\texttt{@stevens.edu}. This research was supported in part by ONR grant N00014-24-1-2522.
}}}}

\author{Razan Andigani, Yaxuan Li, Ivana Collado-Gonzalez, David Storch, Brendan Englot \vspace{-6mm}}

\usepackage{cite}
\usepackage{booktabs}
\usepackage{multirow}
\usepackage{graphicx}
\usepackage{amsmath}
\usepackage{amssymb}
\usepackage{comment}
\usepackage{float}
\usepackage{xcolor}
\begin{document}
\maketitle
\thispagestyle{empty}
\pagestyle{empty}

\vspace{-5mm}

\begin{abstract} 
Maritime missions such as port surveillance, environmental monitoring, and search and rescue may require unmanned surface vehicles to continually observe discrete locations of interest that cannot all be observed at once. We formulate this as a persistent monitoring problem, where the objective is to minimize the time during which a vehicle's belief about each location is incorrect, rather than simply minimizing the time since it was last observed. Using the Age of Incorrect Information (AoII) as our planning objective, we develop a framework that combines online per-target change-rate learning, spatial belief propagation over an unknown spatiotemporal field, and weather-aware perception to account for reduced detection reliability under degraded visibility. At each planning step, the planner selects the next target to observe based on observation urgency, belief uncertainty, perception reliability, and travel cost. We evaluate the framework in the VRX maritime simulator across spatiotemporal fields with different levels of temporal heterogeneity under clear, foggy, and night conditions. Results show that the proposed planner increasingly outperforms non-adaptive baselines as temporal heterogeneity increases, with little or no advantage in nearly homogeneous fields and a clear performance advantage in highly heterogeneous environments.
\vspace{-2mm}
\end{abstract}

\section{Introduction}
\vspace{-1mm}
Maritime missions, including port surveillance, environmental monitoring, and search and rescue, depend on the ability to maintain situational awareness of dynamic environments \cite{8962724, LIU201671}. One important example is the inspection of navigation aids (AtoNs), such as lighted buoys, whose operational status must be monitored to ensure safe vessel navigation \cite{jmse12050819}. As these missions are assigned to unmanned surface vehicles (USVs), a single platform is often required to monitor more targets than it can feasibly observe from any single location. As a result, the USV must constantly decide which objects to visit next while traveling between observation points. Since observing one object necessarily delays observations of the others, each decision affects the accuracy of the maintained beliefs over the region of interest.

This task becomes more difficult in harsh environmental conditions, such as fog and darkness, where camera-based perception is less reliable. Furthermore, targets in real-world environments often evolve at different rates, causing some beliefs to become inaccurate much more rapidly than others. In addition, observations collected at one location may provide information about neighboring locations due to spatial correlations in the environment \cite{7555356, 10.7551/mitpress/3206.001.0001, 6630905}. Taken together, these factors make sequential observation decisions increasingly challenging. Maintaining situational awareness therefore requires determining not only where the current belief is most likely to be inaccurate, but also where a robot is most likely to gather reliable information given its limited travel resources.

\begin{figure}[t]
    \centering   
    \includegraphics[width=0.49\textwidth]{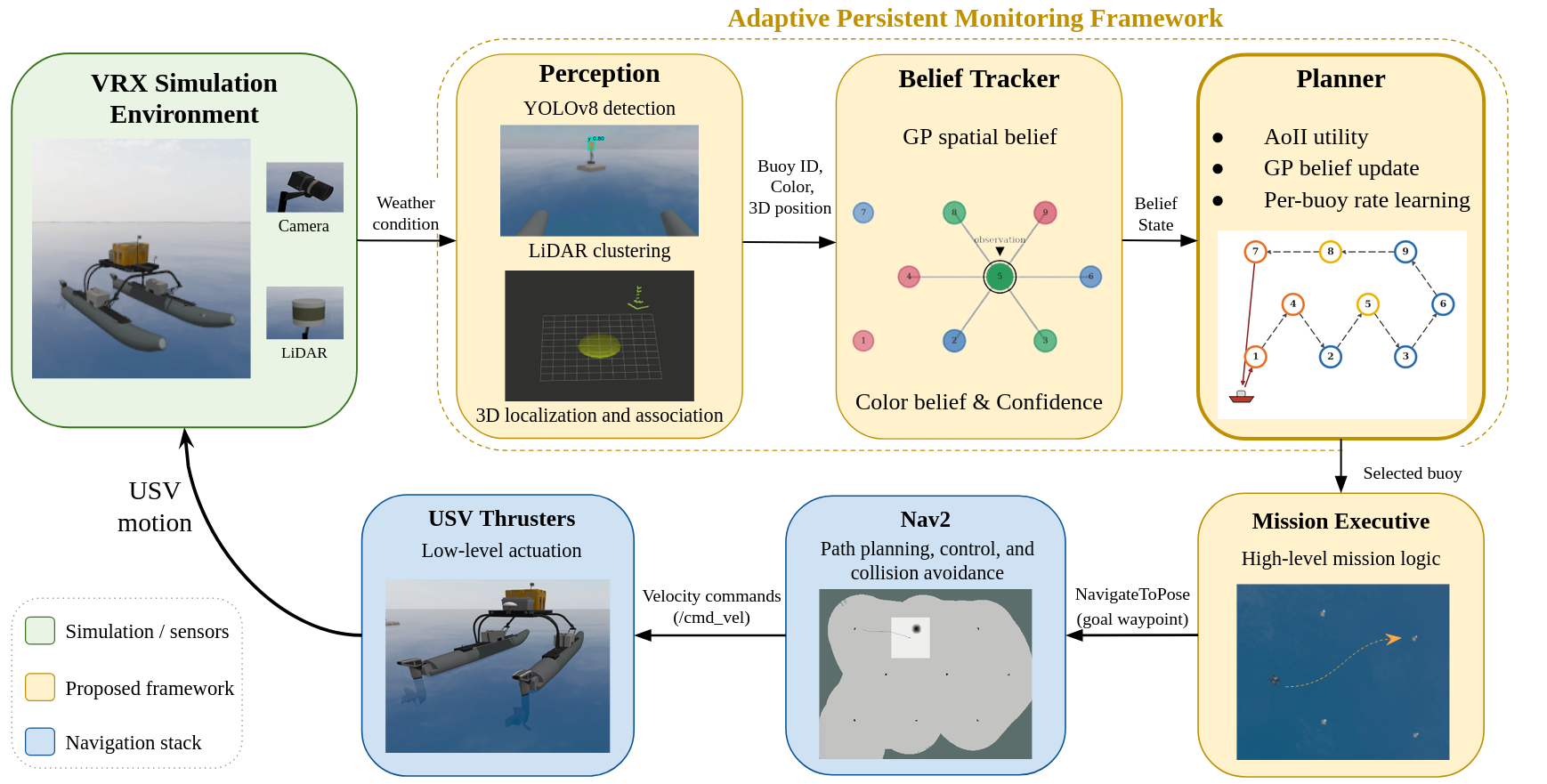}
    \vspace{-2mm}
    \caption{\textbf{System architecture of our persistent monitoring framework.} Camera and LiDAR observations update the belief state, which the planner uses to select the next buoy to observe. The mission executive interfaces with Nav2 to execute the selected waypoint. }
    \label{fig:planner architecture}
    \vspace{-6mm}
\end{figure}

Current approaches largely focus on maintaining information freshness by determining when targets should be revisited \cite{7555356,6630905,6101584,Hollinger2014SamplingbasedRI}. Many of these approaches also assume homogeneous sensing conditions and target dynamics across all operations, assumptions that rarely hold in real-world maritime environments. As a result, maintaining an accurate understanding of the environment remains challenging during long-duration operations. 
To address these challenges, we propose an AoII-driven framework for autonomous maritime monitoring. Age of Incorrect Information (AoII) measures how long the maintained belief remains incorrect rather than simply how old the information is \cite{9137714,6195689,8445851,9380899}. The framework combines spatial belief propagation \cite{6630905,10.7551/mitpress/3206.001.0001}, a weather-aware perception model, and online learning of target change rates within a unified adaptive monitoring approach. To the best of our knowledge, no existing maritime persistent monitoring approach jointly considers all of these factors.

Beyond the planning framework, this work examines the impact of environmental heterogeneity on the effectiveness of adaptive monitoring. When all targets in the environment evolve at similar rates, a fixed cyclical tour is expected to be near-optimal, as there is no structural variation to exploit. However, as targets evolve at different rates, deciding which target to observe next becomes increasingly important. We show that our planner's advantage increases with the variation in target change rates, transitioning from little or no advantage in homogeneous environments to clear gains as temporal heterogeneity increases. 

The contributions of this work are the following:
\begin{itemize}
    \item An AoII-driven persistent monitoring framework that combines belief-aware planning, spatial belief propagation, and weather-aware perception.
    \item An online per-target rate-learning method that estimates a separate change rate for each target from robot observations, informing adaptive revisit planning.
    \item An experimental characterization of the relationship between target-rate heterogeneity and adaptive-monitoring performance, showing that the benefit of adaptive monitoring increases with variation in target change rates. 
    \item A comprehensive simulation-based evaluation capturing realistic USV perception and navigation, with LiDAR-based collision avoidance, vision-based target detection (in which the color displayed on a buoy indicates the status of an underlying spatiotemporal field), and consideration of fog and darkness, demonstrating robustness to perceptual degradation.
\end{itemize}
\vspace{-2mm}

\section{Related Work}
\vspace{-1mm}
\subsection{Persistent Monitoring}
\vspace{-1mm}
Persistent monitoring is concerned with maintaining an up-to-date understanding of environments that evolve continuously by deciding when and where to collect new information. Existing methods have formulated the problem as determining revisit schedules that minimize event-detection latency \cite{7069200}, bound uncertainty in changing environments \cite{6101584}, or allocate sensing effort through optimal control \cite{6332481}.

Other work has considered monitoring spatially correlated and time-varying fields. Lan and Schwager \cite{6630905} optimized periodic trajectories for Gaussian random fields, while Garg and Ayanian \cite{inproceedings34} adapted Gaussian process (GP) models online as new observations became available. Hollinger and Sukhatme \cite{Hollinger2014SamplingbasedRI} proposed sampling-based information-gathering planners for robotic exploration, including GPs and other spatially correlated models.

Yu et al. \cite{7555356} later introduced the \textit{Correlated Orienteering Problem}, in which closed tours were selected so that observations at one location would help reduce uncertainty at neighboring locations due to spatial correlation. These methods generally model the field using a Gaussian process and aim to minimize variance. We adopt the same correlation-aware belief model, but optimize for correctness (via AoII) rather than variance, and we estimate each target's change rate online rather than assuming fixed dynamics. 

Nonetheless, most methods still assume that a target's dynamics are known and homogeneous throughout the region of interest. Maritime environments often violate those assumptions. Target characteristics can evolve at heterogeneous, unknown rates, so a planner must learn how quickly each target evolves and decide where a robot's effort is most valuable.
\vspace{-1mm}

\subsection{Age of Information and Age of Incorrect Information}
\vspace{-1mm}
The Age of Information (AoI) from the communication literature provides a simple means of measuring how stale the monitored data is. Kaul et al. \cite{6195689} introduced the metric and studied how often a source should report to keep the information fresh. The metric has since been extensively reviewed, with Yates et al. \cite{9380899} providing a survey of the field. Although minimizing AoI promotes frequent visits, it penalizes an unchanged target just as heavily as one that has changed. To better relate information freshness to estimation accuracy, Kam et al. \cite{8445851} introduced an \textit{effective age} metric that scales with information error. In a similar spirit, Maatouk et al. \cite{9137714} proposed the Age of Incorrect Information (AoII), which only penalizes when the receiver's belief is incorrect. 

These metrics were originally developed for communication systems, where updates are periodically generated at a source and transmitted to a receiver. In our case, however, a single USV must physically travel to obtain new observations, and successful updates depend on a robot perception stack. Belief errors therefore accumulate while targets remain unobserved. We therefore adopt AoII as our criterion, assessing its performance over a spatially correlated belief space rather than a set of independent sources. 
\vspace{-1mm}

\subsection{Marine Robotics and Degraded Perception}
\vspace{-1mm}
Advances in marine robotics have focused on autonomous navigation, motion planning, and control for USVs operating in complex maritime environments \cite{9864318,10804093}. At the same time, research on maritime perception has shown that adverse conditions such as fog, haze, and reduced illumination, substantially degrade object detection and the reliability of visual sensing \cite{ZHAO2024107513}.

In spite of these advances, little attention has been given to incorporating perception reliability into persistent monitoring decisions. Current persistent monitoring methods (Section~II-A) assume that once the target is visited, the observation is reliable; hence, weather-dependent sensing reliability has not been considered when deciding which target to observe next \cite{6101584,6332481,6630905}.

Our framework bridges these two areas by integrating weather-aware perception reliability into an AoII-based persistent monitoring framework, along with spatial belief propagation and online per-target rate learning.
\vspace{-2mm}

\section{Problem Formulation and Methodology}
\vspace{-1mm}
\subsection{System Overview}
\vspace{-1mm}
The proposed system is implemented in the VRX/Gazebo simulator \cite{8962724}, where a single USV persistently monitors a field of buoys whose displayed colors evolve over time. As shown in Fig.~\ref{fig:planner architecture}, the framework consists of four components: perception, belief tracking, planning, and navigation.

Camera and LiDAR observations are used to detect buoy colors and positions. These observations update the belief state. The planner then selects the next buoy to observe, and Nav2 \cite{macenski2020marathon2} executes the selected waypoint.

\subsection{Problem Formulation}
\vspace{-1mm}
\subsubsection{Setup}
We consider the problem of  persistent monitoring where a single USV continuously observes a set of $N$ 
buoys at fixed, known positions $\mathbf{x}_i$, $i \in \{1,\dots,N\}$. Each buoy displays a color $c_i(t) \in \mathcal{C} = \{\mathrm{blue}, \mathrm{green}, \mathrm{yellow}, \mathrm{red}\}$ which evolves over time. The USV maintains an estimate $\hat{c}_i(t)$ and an associated confidence $q_i(t)\in[0,1]$ for each buoy, which are updated from observations. The true color $c_i(t)$ is available only for evaluation.
Let $\ell_i(t)$ denote the time at which buoy $i$ was most recently observed, and let $\Delta t_i(t)=t-\ell_i(t)$ denote the elapsed time since that observation.

Since the USV cannot observe all the buoys simultaneously, it must repeatedly determine which buoy to visit next. The goal is to maintain an accurate estimate of every buoy's displayed color over the monitoring period $[0,T]$ while accounting for the vehicle's travel constraints.

\subsubsection{Monitored Field}
Buoy colors are generated from an underlying spatiotemporal scalar field exhibiting spatial correlation. As such, neighboring buoys undergo similar color changes. The buoy colors serve as a simple representation of changing conditions at fixed monitoring locations, such as contamination or hazard levels during a maritime incident.

The field consists of a small number of spatial regions $r$, each represented by a Gaussian basis function, whose amplitudes $A_r(t)$ evolve according to a mean-reverting Ornstein-Uhlenbeck (OU) process,
\begin{equation}
\mathrm{d}A_r = \theta(\mu - A_r)\,\mathrm{d}t + \sigma\,\mathrm{d}W,
\label{eq:ou}
\end{equation}
where $\theta$ is the mean-reversion rate, $\mu$ is the long-term mean, and $\sigma$ is the diffusion coefficient. In addition, each region has an update interval $\Delta_r$ which determines how rapidly nearby buoy colors evolve.

The scalar field value at buoy $i$ is then given by 
\begin{equation}
f_i(t)
=
\sum_{r}
A_r(t)
\exp\!\left(
-\frac{\|\mathbf{x}_i-\mathbf{x}_r\|^2}{2\ell_r^2}
\right)
+ o_i,
\label{eq:field}
\end{equation}
where $\mathbf{x}_r$ and $\ell_r$ denote the center and spatial length scale of region $r$, respectively. We use $\theta=0.01$\,s$^{-1}$ and $\sigma=0.07$ for both layouts, with $\ell_r=35$\,m for the uniform layout and $40$\,m for the clustered layout. The displayed buoy color is obtained by thresholding the scalar field value into four discrete levels: $0\le f_i<0.3$ for blue, $0.3\le f_i<0.6$ for green, $0.6\le f_i<0.9$ for yellow, and $f_i\ge0.9$ for red.

For reproducibility, the per-buoy offset $o_i$ and the underlying OU field realization are determined by a fixed random seed. Each $o_i$ is a constant time-invariant offset that gives buoy $i$ a distinct field value.

\subsubsection{Age of Incorrect Information (AoII)}
The objective of our planner is to minimize the mean Age of Incorrect Information (AoII) over all monitored buoys. The instantaneous staleness of buoy $i$ is defined as
\begin{equation}
s_i(t)=
\ln\!\left(1+\frac{t-\ell_i(t)}{\tau_i}\right),
\label{eq:staleness}
\end{equation}
where $\tau_i$ is a normalization constant described in Section III-B4. The AoII of buoy $i$ is the time-averaged staleness accumulated only while the maintained belief is incorrect:
\begin{equation}
\mathrm{AoII}_i=
\frac{1}{T}
\int_0^T
s_i(t)
\mathbf{1}\!\big[\hat{c}_i(t)\neq c_i(t)\big]
\mathrm{d}t,
\label{eq:aoii_i}
\end{equation}
where $\mathbf{1}[\cdot]$ is equal to 1 if $\hat{c}_i(t)\neq c_i(t)$ and 0 otherwise. The result is the mean AoII across all monitored buoys,
\begin{equation}
\mathrm{Mean\ AoII}
=
\frac{1}{N}
\sum_{i=1}^{N}
\mathrm{AoII}_i.
\label{eq:mean_aoii}
\end{equation}

\subsubsection{Per-Buoy Normalization}
To account for different buoy change rates, AoII is normalized by each buoy's change timescale,
\begin{equation}
\tau_i=\frac{1}{\lambda_i},
\label{eq:tau}
\end{equation}
where $\lambda_i$ is the mean ground truth change rate of buoy $i$. Both $\lambda_i$ and $\tau_i$ depend only on the ground truth field dynamics, are used only for evaluation, and are not available to the planner.

For buoys with fewer than two ground-truth color changes during the trial, $\tau_i$ is replaced by a fixed reference value $\tau_{\mathrm{ref}}$ of 817\,s for clustered fields and 1603\,s for uniform fields.

\subsubsection{Heterogeneity Measure}
The primary experimental variable in this work is the variability in buoy change rates throughout the environment. This is measured in terms of the coefficient of variation of the buoy change rate vector,
\begin{equation}
\mathrm{CV}(\lambda)=
\frac{\operatorname{std}_i(\lambda_i)}
{\operatorname{mean}_i(\lambda_i)}
\label{eq:cv}
\end{equation}
where $\lambda_i=0$ for static buoys. A value of $\mathrm{CV}(\lambda)=0$ indicates that all buoys evolve at the same rate, while larger values indicate higher temporal heterogeneity. Because $\mathrm{CV}(\lambda)$ is normalized by the mean change rate, it measures the variability of target change rates rather than the overall speed of changes in the environment. Together with the per-buoy AoII normalization described in Section~III-B4, this provides a standardized basis for comparing temporal heterogeneity across all experiments.

\subsection{AoII Utility Function}
At each planning step, the planner evaluates the utility of every buoy and selects the next one. The utility function takes into account observation urgency, belief uncertainty, perception reliability, and travel cost,
\begin{equation}
\tilde{U}_i=
\frac{s_i\,h_i\,p_i}
{t_i^{\mathrm{travel}}+t_0},
\label{eq:utility}
\end{equation}
where $t_0$ is a small positive constant that prevents nearby buoys from receiving excessively large utility values.

The urgency term, $s_i$, uses the logarithmic staleness function in Eq. (\ref{eq:staleness}), but uses the learned time constant $\hat{\tau}_i$ since the true change rates are unknown:
\begin{equation}
s_i=
\ln\!\left(
1+\frac{\Delta t_i}{\hat{\tau}_i}
\right).
\label{eq:urgency}
\end{equation}

The uncertainty term in Eq. (\ref{eq:utility}) is defined as $h_i=1-q_i$, where $q_i$ represents the confidence level of the current belief (Section~III-D). The perception term, $p_i$, denotes the reliability of visual sensing under the current environmental conditions (Section~III-E). The travel cost is given by $t_i^{\mathrm{travel}}=d_i/v$, where $d_i$ is the distance to buoy $i$ and $v$ is the average travel speed.

To prevent starvation, a coverage floor is applied to overdue buoys, 
\begin{equation}
\mathrm{overdue}(i)=
\min\!\left(
3,\,
\frac{t_i^{\mathrm{phys}}}
{2T_i^{\mathrm{rev}}}
\right),
\label{eq:overdue}
\end{equation}
where $t_i^{\mathrm{phys}}$ is the time since buoy $i$ was last visited. The estimated revisit interval is
\begin{equation}
T_i^{\mathrm{rev}}
=
\frac{
n\,\bar I_i
+
w_0T_{\mathrm{def}}
}
{
n+w_0
},
\label{eq:trevisit}
\end{equation}
where $\bar I_i$ is the mean of the most recent physical revisit intervals observed for buoy $i$, $T_{\mathrm{def}}$ is the default revisit interval, and $w_0$ determines the influence of the default interval before sufficient revisit data are available.

The final utility is then given by
\begin{equation}
U_i = 
\max\!\left(
\textcolor{black}{\tilde{U}}_i,\,
\frac{B_0\,\mathrm{overdue}(i)}
{t_i^{\mathrm{travel}}+t_0}
\right),
\label{eq:floor}
\end{equation}
where $B_0$ is a baseline constant. The floor is activated only when $t_i^{\mathrm{phys}}>2T_i^{\mathrm{rev}}$; otherwise, the original utility is used. The overdue factor is capped at 3.

The planner then selects the buoy with the highest utility,
\[
i^*=\arg\max_i U_i.
\]

\subsection{GP-Based Confidence Update}
Observing one buoy provides information about neighboring buoys through spatial correlation. The planner uses a spatial kernel to propagate confidence between nearby buoys, without changing their estimated colors. The planner maintains an accumulated propagated confidence value, $v_i$, for each buoy. Whenever buoy $m$ is observed with confidence $q_m$, neighboring buoys are updated according to
\begin{equation}
v_i = 
\min\!\left(
v_{\max},
\;
v_i +
k(\mathbf{x}_i,\mathbf{x}_m)\,
q_m\,
(1-v_i)
\right),
\label{eq:vupdate}
\end{equation}
where $k(\mathbf{x}_i,\mathbf{x}_m)$ is the spatial kernel relating buoys $i$ and $m$, and $v_{\max}
$ is the maximum propagated confidence. Propagation occurs only when $k(\mathbf{x}_i,\mathbf{x}_m)\ge k_{\min}$, where $k_{\min}$ is the minimum kernel value required for confidence propagation. We use a squared exponential kernel function. The estimated color of a neighboring buoy is updated only through direct observations. This avoids unverified state updates, but can increase confidence in stale estimates.

The propagated confidence decays over time according to
\begin{equation}
q_i^{\mathrm{GP}}(t)
=
v_i
e^{-\eta(t-t_i^{\mathrm{upd}})},
\label{eq:gpconf}
\end{equation}
where $t_i^{\mathrm{upd}}$ is the time at which the propagated confidence was last updated and $\eta$ is the confidence decay rate.

The direct confidence, $q_i^{\mathrm{raw}}$, is obtained from the latest observation, decays over time, and is scaled by the weather factor $\beta_{\mathrm{w}}$. It is then combined with the propagated confidence using a probabilistic OR,
\begin{equation}
q_i
=
1-
\big(1-q_i^{\mathrm{raw}}\big)
\big(1-wq_i^{\mathrm{GP}}\big),
\label{eq:ceff}
\end{equation}
where $w$ is a trust weight controlling the contribution of the propagated confidence. Setting $w=0$ yields the No-GP ablation considered in our experiments, for which $q_i=q_i^{\mathrm{raw}}$. The planner parameters used in this paper's experiments are summarized in Table~\ref{tab:params}.

\begin{table}[t]
\caption{Planner parameters used in the experiments.}
\label{tab:params}
\centering
\tiny
\begin{tabular*}{0.65\columnwidth}{@{\extracolsep{\fill}}lc@{}}
\hline
Symbol & Value \\
\hline
$t_0$ & 30\,s \\
$B_0$ & 5 \\
$T_{\mathrm{def}}$, $w_0$ & 1400\,s, 3 \\
$k_{\min}$, $v_{\max}$ & 0.1, 0.85 \\
$\ell_k$ & 80\,m / 25\,m \\
$\eta$ & $\ln 2/b_0$ \\
$w$ & 0.6 \\
$v$ & 1.2\,m/s \\
\hline
\vspace{-9mm}
\end{tabular*}
\end{table}
\vspace{-1mm}

\subsection{Weather-Aware Perception}
Fog and darkness reduce detection range and observation confidence. To account for this, the planner scales the direct confidence, propagated confidence, and perception reliability using a weather factor, $\beta_\mathrm{w}\in(0,1]$.

The perception reliability term is defined as 
\begin{equation}
p_i=\beta_{\mathrm{w}}\,
\rho(d_{\mathrm{app}}),
\label{eq:pobs}
\end{equation}
where $d_{\mathrm{app}}=8\,\mathrm{m}$ is the fixed observation distance. The observation model $\rho(d)$ uses weather-dependent distance tiers, giving $p_i=\{0.95,\,0.64,\,0.71\}$, under clear, fog, and night conditions. These values are fixed design parameters. Since the observation distance is fixed, $p_i$ is the same for all buoys and does not directly change their ranking. Weather still influences the decision by reducing confidence and increasing the effect of the coverage floor.

For the no-weather ablation considered in our experiments, we set $\beta_\mathrm{w}=1$ and use the clear-weather distance thresholds.

\subsection{Online Per-Buoy Rate Learning}
Since the change rates of the buoys are unknown, the planner estimates them online from observation history. Each buoy's color changes are modeled as a Poisson process with rate $\lambda_i$ and a conjugate $\mathrm{Gamma}(a_0,b_0)$ prior. 
Here, $n_i$ is the number of visits where the observed color differs from the previous visit, and $T_i$ is the time between the first and most recent visits. Changes between visits may be missed, especially for faster-changing buoys. The estimated change rate is given by the posterior mean,
\begin{equation}
\hat{\lambda}_i=
\frac{a_0+n_i}{b_0+T_i},
\qquad
\hat{\tau}_i=
\frac{1}{\hat{\lambda}_i}
=
\frac{b_0+T_i}{a_0+n_i},
\label{eq:estimator}
\end{equation}
where $\hat{\lambda}_i$ is the estimated change rate and $\hat{\tau}_i$ is the corresponding time constant. The prior parameters are set to $a_0=1$ and $b_0=715$\,s for the uniform layout and $400$\,s for the clustered layout. $b_0$ is a fixed estimate of one monitoring cycle and is shared by all buoys. It does not use the true change rate of any individual buoy. The estimate is updated as observations accumulate. The learned time constant $\hat{\tau}_i$ is then used in Eq. (\ref{eq:urgency}).

For the shared-timescale ablation considered in our experiments, a single monitoring timescale is estimated online from recent monitoring cycles and applied uniformly across all buoys. 
\vspace{-1mm}

\section{Experimental Setup}
\subsection{Simulation Platform}
\vspace{-1mm}
Experiments were conducted in the Virtual RobotX (VRX) simulator using the WAM-V USV with ROS2 Jazzy and Nav2. Separate proportional speed and 
PD  yaw-rate controllers executed velocity commands issued by Nav2.
\vspace{-1mm}

\subsection{Environments}
\begin{figure}[t]
    \centering
    \includegraphics[width=\columnwidth]{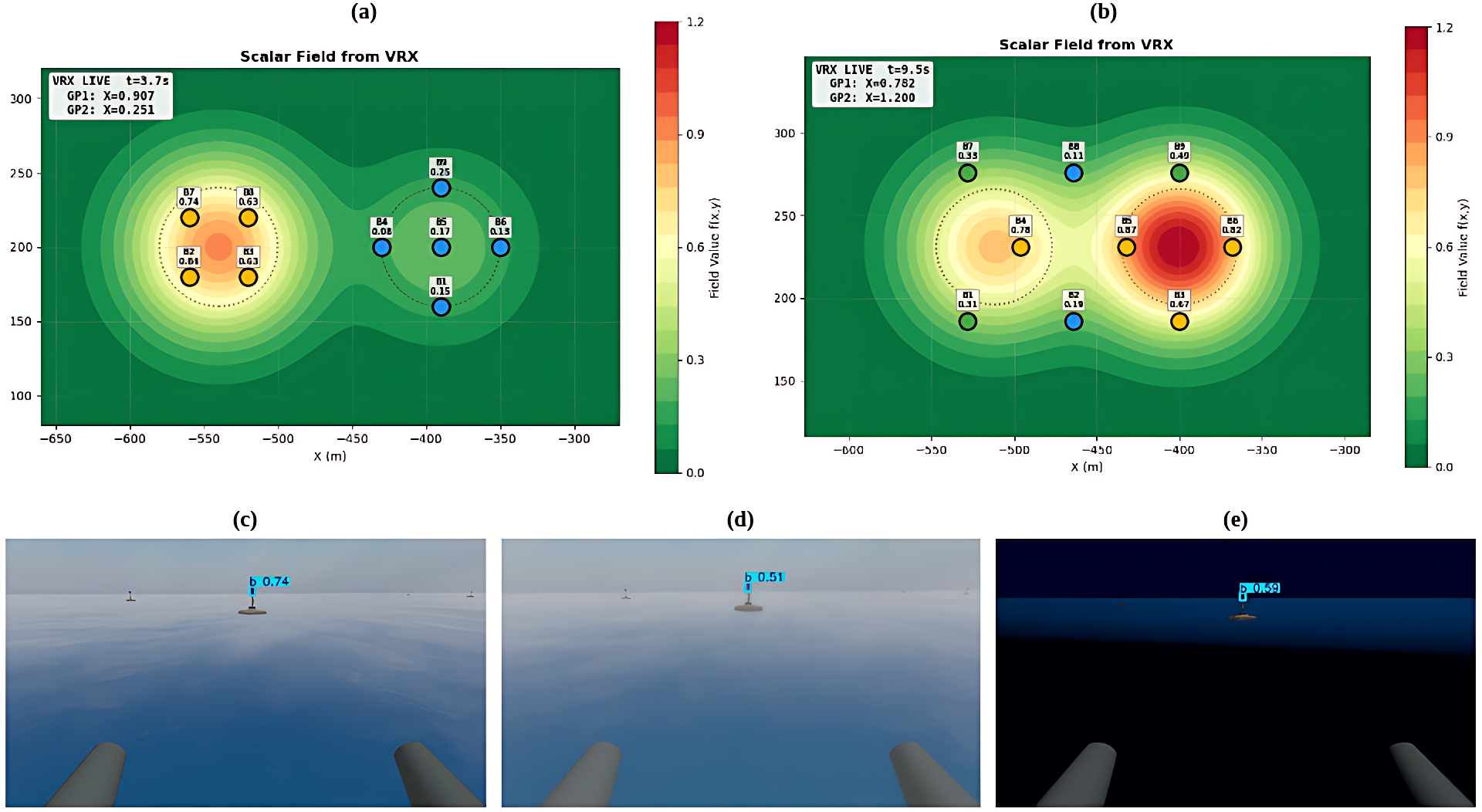}
    \vspace{-6mm}
    \caption{\textbf{Buoy layouts and ambient conditions considered.}
    (a) ``Clustered field" with two separate, individually correlated regions.
    (b) ``Uniform field" with spatial correlation throughout.
    The background color map represents the underlying scalar field, while colored circles denote buoy locations and their corresponding displayed colors.
    (c)-(e) Example camera views (with color detections and confidence) under clear, fog, and night conditions.}
    \label{fig:field_envs}
    \vspace{-6mm}
\end{figure}

\vspace{-1mm}
Fig.~\ref{fig:field_envs} shows the two spatial distributions of nine buoys used for experimental evaluation, and the mixtures of Gaussian basis function pairs which define their spatial fields. \textbf{Clustered.} Two distinct spatially correlated regions, with independent dynamics, result in a highly correlated field within each cluster and weak correlation between clusters. \textbf{Uniform.} A 3x3 grid encompassing two overlapping Gaussian basis functions, with strong correlation throughout. 

Each buoy displays one of four colors determined by the value of the underlying spatiotemporal field at its fixed location. For each field seed, the spatial correlations remain fixed, and the underlying scalar field associated with each basis function evolves in time according to its own distinct OU dynamics, described in Sec. III-B. In the uniform layout, however, the two basis functions overlap, so some buoys are influenced by both. Buoys change color whenever their field values cross a color threshold. Hence, neighboring buoys can exhibit similar colors while changing at different rates.  

Heterogeneity is varied by changing the update interval of the slower basis function, keeping the faster basis function's interval fixed. Changing this value produces fourteen uniform fields whose per-buoy update rates have $\mathrm{CV}(\lambda)$ values ranging from 0.44 to 1.54. Because different field seeds can produce different realized $\mathrm{CV}(\lambda)$ values for the same update interval, we report heterogeneity using the measured $\mathrm{CV}(\lambda)$ instead of the intervals. To evaluate if the trend holds for clustered heterogeneity, we also evaluate one clustered field (seed 54) under clear weather.

Each configuration is evaluated under three weather conditions: clear, fog, night. Night reduces ambient light, and fog is simulated by applying a post-process degradation effect to the camera's image (Gaussian blur with haze blend).
\vspace{-2mm}

\subsection{Perception}
\vspace{-1mm}
The WAM-V is equipped with a forward-facing RGB camera and a LiDAR. A YOLOv8s detector identifies buoy colors, and each detection is associated with a LiDAR cluster to recover the buoy's 3D position and update its belief state. Detections of non-target buoys encountered while traveling between waypoints also update their corresponding beliefs. The estimated color of each buoy is determined from the most recent five detections, with a true color change requiring three detections to update the estimate.
\vspace{-1mm}

\subsection{Baselines and Ablations}
\vspace{-1mm}
We compare six planners that share the same perception and navigation stack, and they differ only in the high-level waypoint generator. 

The first two baselines isolate the belief-driven component of the planner: Fixed Tour ignores the belief entirely, while Greedy-AoI acts on age of information alone. In our set of ablations, the difference between AoII-GP (per-buoy) and AoII-GP (shared timescale) highlights the impact of learning a separate adaptive timescale for each buoy rather than using a single shared timescale for the entire field. The remaining ablations remove the GP and the weather model in turn, keeping the proposed per-buoy temporal adaptation.

\subsection{Evaluation Metrics}
\vspace{-1mm}
\textbf{Performance metric.} We evaluate performance with time-averaged Age of Incorrect Information (Mean AoII) defined in Eq. (\ref{eq:mean_aoii}). Before averaging, each buoy's AoII is normalized using the ground-truth change timescale defined in Eq. (\ref{eq:tau}). Mean AoII is computed over the steady-state evaluation window and averaged across all monitored buoys. Mean AoII is used as the primary metric because it captures the overall monitoring performance across all buoys and over time, while Peak AoII is reported as a secondary measure of worst-case performance.

\textbf{Normalized score.} We report the relative reduction in Mean AoII achieved by each method relative to the Fixed Tour baseline, defined as 
\begin{equation}
\mathrm{Adv}_X=
\frac{
\mathrm{Mean\ AoII}_{\mathrm{Fixed}}
-
\mathrm{Mean\ AoII}_X
}
{
\mathrm{Mean\ AoII}_{\mathrm{Fixed}}
},
\label{eq:adv}
\end{equation}
where a positive value indicates lower AoII than the baseline. Fixed Tour is used as the common reference because it represents a non-adaptive monitoring method against which all adaptive methods are evaluated.

\textbf{Secondary metrics.} We also report the peak AoII, the 95th-percentile AoII, the mismatch fraction (the fraction of time the planner's belief is incorrect), and the total distance traveled. The steady-state window begins after the planner completes its first full monitoring cycle following the initial exploration sweep and continues until the end of the trial. All reported metrics are computed over this window. 
\vspace{-1mm}

\subsection{Trials}
\vspace{-1mm}
Each trial begins with the exploration sweep that observes each buoy for 5\,s to initialize its color and confidence. The rate estimator is not updated during the sweep. Each trial is also initialized with a field seed that determines the buoy layout and underlying color dynamics. All planners are evaluated on the same set of seeds. Because each field seed represents a different heterogeneity level rather than a repeated trial, results are reported per seed instead of averaged across seeds. 
Each (planner, field, and weather) configuration was run once. In a separate repeatability check of six fixed configurations (two or three runs each), the median run-to-run variation in Mean AoII was $6$\%, with a maximum of $28$\%. We therefore focus on the overall change in performance with heterogeneity across fields.

All trials run for 25,000 simulation steps. Due to VRX's high-fidelity vehicle and sensor simulation, each trial requires 7-12 hours of wall-clock time, depending on the workstation. Since all metrics are computed in simulation time, the results are unaffected by differences in execution speed.

\section{Experimental Results}
Unless stated otherwise, all results in this section use the uniform field layout. The clustered layout is analyzed separately in Section~V-E.
\vspace{-2mm}
\subsection{Heterogeneity Scaling}
\begin{figure}[t]
    \centering
    \includegraphics[width=0.7\columnwidth]{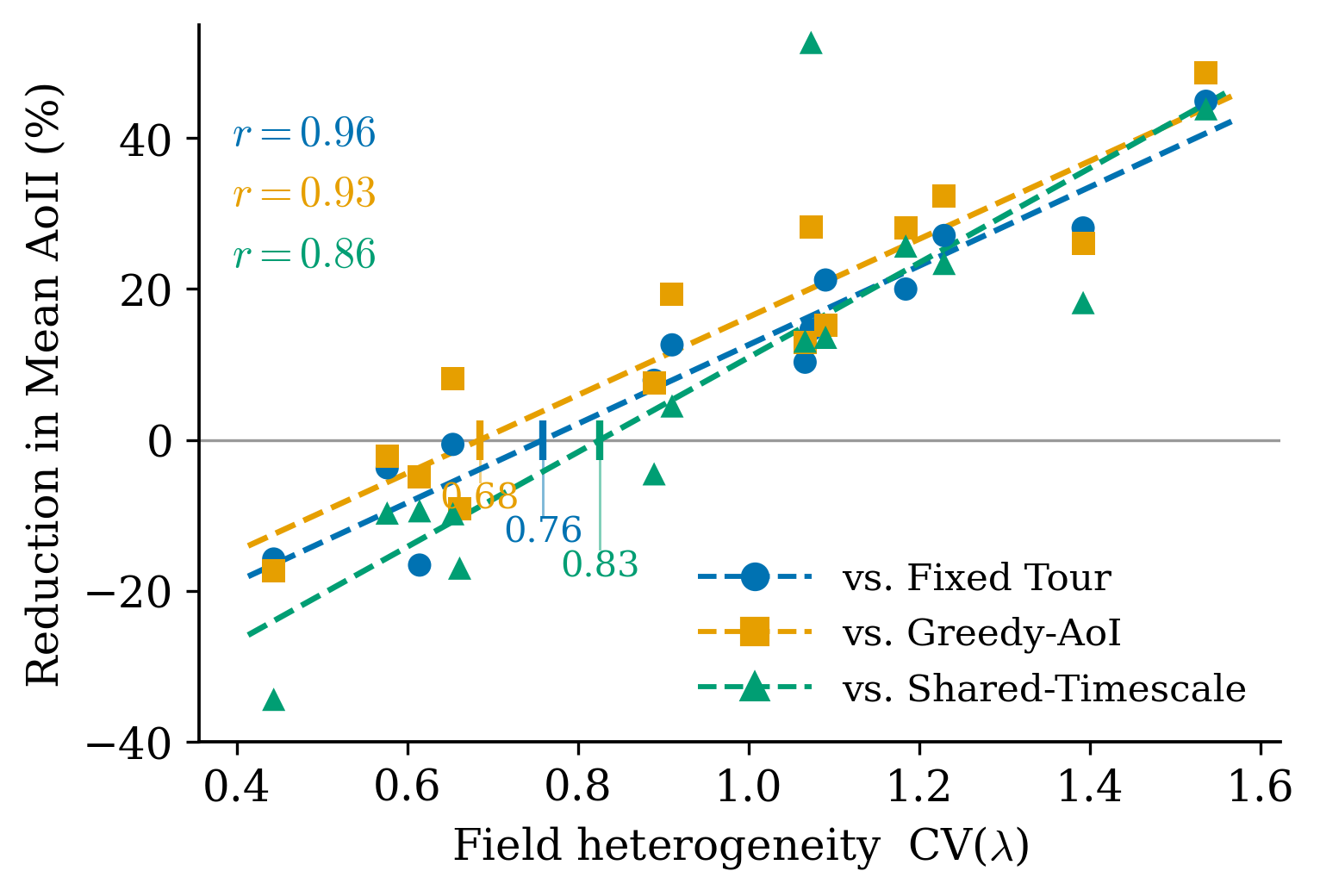}
    \vspace{-3mm}
    \caption{\textbf{Benefit of adaptive monitoring versus target-rate heterogeneity.} Reduction in normalized Mean AoII relative to the Fixed Tour, Greedy-AoI, and shared timescale planners. Dashed lines show least-squares fits.}
    \label{fig:planner_adv}
    \vspace{-7mm}
\end{figure}

The primary question addressed in this work is whether the benefit of adaptive monitoring depends on the temporal heterogeneity of the environment. Figure~\ref{fig:planner_adv} shows the reduction in normalized Mean AoII achieved by our planner relative to the three comparison planners as a function of the measured field heterogeneity, $\mathrm{CV}(\lambda)$. Across the 14 uniform fields considered, our planner's advantage increases with target-rate heterogeneity for all three baseline comparisons. This relationship is confirmed by the linear fits. The Pearson correlation coefficients are $r = 0.96$ for the Fixed Tour, with a $95$\% confidence range of $0.93-0.99$; $r=0.93$ for Greedy AoI, with a range of $0.84-0.98$; and $r=0.86$ for the Shared-Timescale planner, with a range of $0.67-0.98$. The level of target-rate heterogeneity at which our planner begins to outperform each baseline also increases as the baseline becomes stronger. This occurs at approximately $\mathrm{CV}(\lambda)=0.68$, $0.76$, and $0.83$ for the Greedy-AoI, Fixed Tour, and shared-timescale baselines.

\begin{figure*}[t]
    \centering
    \includegraphics[width=0.85\textwidth]{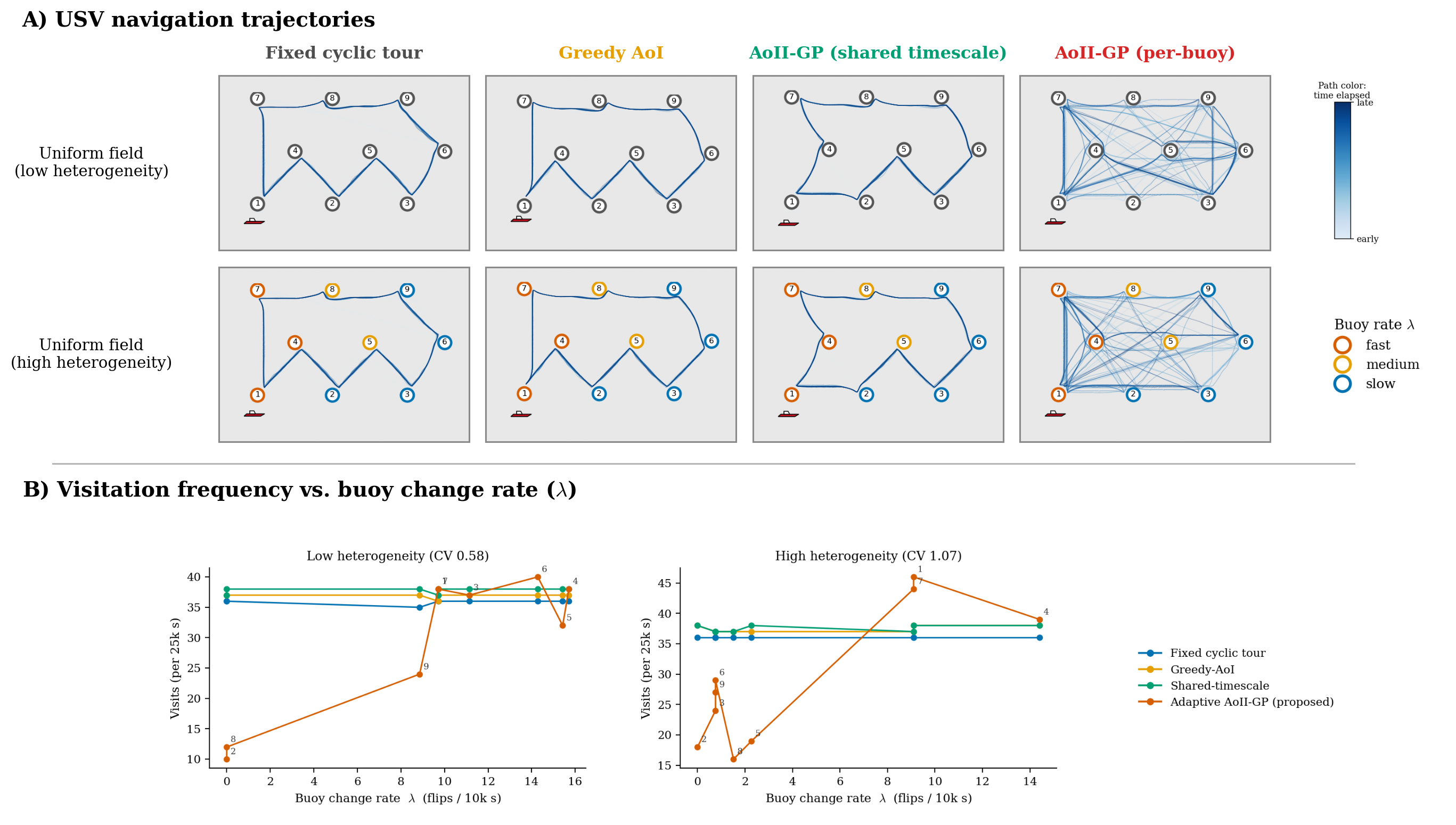}
    \vspace{-2mm}
    \caption{\textbf{Revisit behavior under different levels of temporal heterogeneity.} (a) USV trajectories. (b) Number of visits to each buoy versus its change rate. Under high heterogeneity, our planner prioritizes faster-changing buoys, whereas the other planners maintain nearly uniform revisits.}
    \label{fig:traj}
    \vspace{-4mm}
\end{figure*}

Figure~\ref{fig:traj} shows that planners revisit the buoys at similar frequencies in nearly homogeneous fields. As target-rate heterogeneity increases, however, our planner increasingly prioritizes the fastest changing buoys while the Fixed Tour continues to revisit all buoys at nearly equal frequencies.

Table II shows planner performance across different levels of target-rate heterogeneity. In nearly homogeneous fields, our planner shows little or no improvement over the Fixed Tour baseline and even performs worse (e.g., $-16\%$ for seed~58, $-10\%$ for seed~48, $-4\%$ for seed~46, and $0\%$ for seed~47). In these fields, the Fixed Tour or Shared-Timescale planner generally performs best, implying that when all buoys evolve at similar rates there is little temporal structure for a per-buoy adaptive planner to exploit. As target-rate heterogeneity increases, however, our planner becomes the best performing approach. For fields with $\mathrm{CV}(\lambda)\gtrsim0.9$, our planner reduces Mean AoII by up to $46\%$ relative to the Fixed Tour baseline (seed 62), with substantial improvements across the remaining high heterogeneity fields.

For fields with similar values of $\mathrm{CV}(\lambda)$, some seeds produced different outcomes. For example, seeds~58 and~47 have $\mathrm{CV}(\lambda)$ values of 0.61 and 0.65, yet our planner changes Mean AoII by $-16\%$ and $-1\%$. This suggests that target-rate heterogeneity cannot be the only factor determining planner performance in this range. Differences in the spatial distribution of the buoys and the assignment of change rates also influence the benefit of adaptive revisit planning. Still, the overall trend across all fields indicates that temporal heterogeneity is the strongest driver of adaptive performance.

\begin{table}[t]
\caption{\textbf{Planner performance across different levels of target-rate heterogeneity in the uniform field.}}
\vspace{-3mm}
\label{tab:representative}
\centering
\tiny
\begin{tabular}{cccccc}
\toprule
Seed &
$\mathrm{CV}(\lambda)$ &
Fixed &
Greedy &
Shared &
Ours \\
\midrule
45 & 0.44 & 0.113 & 0.112 & \textbf{0.098} & 0.131 \\
46 & 0.58 & 0.116 & 0.117 & \textbf{0.110} & 0.120 \\
58 & 0.61 & \textbf{0.052} & 0.058 & 0.055 & 0.060 \\
47 & 0.65 & 0.070 & 0.076 & \textbf{0.064} & 0.070 \\
48 & 0.66 & 0.070 & 0.071 & \textbf{0.066} & 0.077 \\
43 & 0.89 & 0.048 & 0.048 & \textbf{0.043} & 0.044 \\
59 & 0.91 & 0.054 & 0.059 & 0.049 & \textbf{0.047} \\
44 & 1.07 & 0.041 & 0.042 & 0.042 & \textbf{0.037} \\
42 & 1.07 & 0.039 & 0.046 & 0.070 & \textbf{0.033} \\
61 & 1.09 & 0.047 & 0.043 & 0.043 & \textbf{0.037} \\
60 & 1.18 & 0.046 & 0.051 & 0.049 & \textbf{0.036} \\
49 & 1.23 & 0.046 & 0.049 & 0.044 & \textbf{0.033} \\
63 & 1.39 & 0.040 & 0.038 & 0.035 & \textbf{0.028} \\
62 & 1.54 & 0.035 & 0.038 & 0.035 & \textbf{0.019} \\
\bottomrule
\end{tabular}
\vspace{-6mm}
\end{table}

\vspace{-1mm}

\subsection{Weather Robustness}
\begin{figure}[H]
    \vspace{-4mm}
    \centering
    \includegraphics[width=0.7\columnwidth]{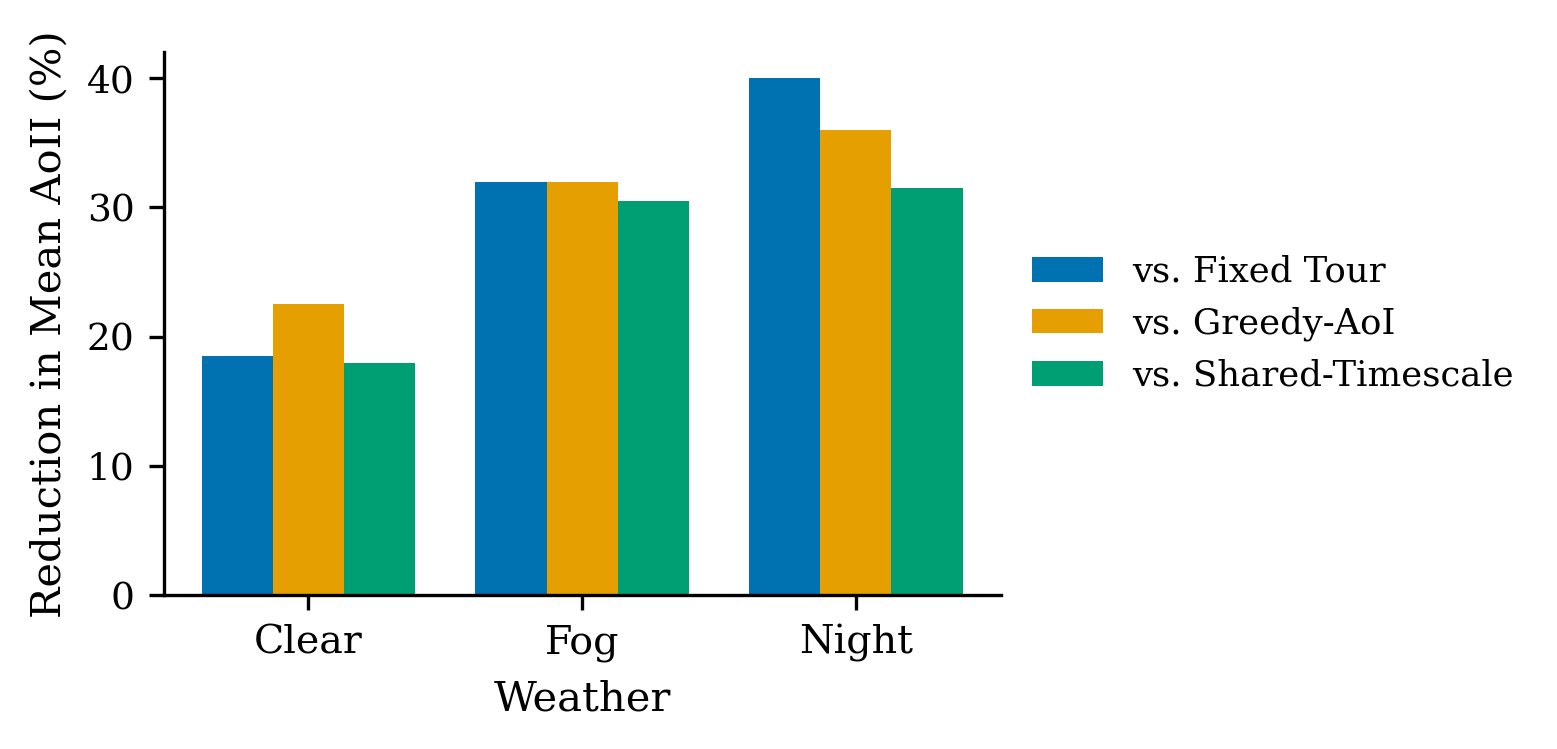}
    \vspace{-3mm}
    \caption{\textbf{Performance under degraded visibility.} Reduction in normalized Mean AoII achieved by our planner relative to the other planners under clear, fog, and night conditions. Results are averaged over two high-heterogeneity fields (seeds~44 and~49).}
    \label{fig:weather}
    \vspace{-4mm}
\end{figure}

We next evaluate whether our planner remains effective as perception degrades. Figure~\ref{fig:weather} shows the reduction in normalized Mean AoII achieved by our planner relative to the Fixed Tour, Greedy-AoI, and Shared-Timescale baselines under the three weather conditions considered. To isolate the effect of perception while keeping temporal heterogeneity approximately fixed, the results are averaged over two representative heterogeneous fields (seeds~44 and~49).

Relative to the Shared-Timescale planner, the reduction in Mean AoII increases from approximately $18\%$ in clear weather to about $30\%$ under both fog and night conditions. This difference is within the run-to-run variation reported in Section~IV-F. In contrast, degraded visibility provides little benefit on the low-heterogeneity control field (seed~45), where our planner remains comparable to or worse than the non-adaptive baselines.

\subsection{Secondary Performance Metrics}
Table~\ref{tab:secondary} reports the remaining evaluation metrics averaged over the eight high-heterogeneity fields. Our planner consistently achieves the best performance, with the lowest Mean AoII, lowest 95th-percentile AoII, and lowest mismatch fraction. These results show that our planner maintains more accurate buoy-state estimates while reducing prolonged periods of outdated beliefs. Our planner also travels the shortest total distance, requiring approximately 7-8\% less travel than the other planners over the same monitoring period.
The only metric for which our planner does not achieve the best performance is Peak AoII. This is expected because the planner prioritizes rapidly changing buoys, which can allow a slowly changing buoy to reach a larger worst-case age. The coverage floor helps limit this only partly, since it activates only when a buoy is overdue by more than twice its estimated revisit interval. This interval can increase when a buoy is visited less frequently. A stricter coverage floor or a maximum-age constraint could further reduce Peak AoII.

\vspace{-1mm}
\subsection{Ablation Study}
\vspace{-1mm}
We perform an ablation study, in which each component of the proposed framework is removed in turn. Table~\ref{tab:ablation} presents the change in Mean AoII for representative high, medium, and low-heterogeneity fields (seeds~49,~44, and~45). Positive values indicate that the removal of a component results in an increase in Mean AoII.


Across the heterogeneous fields, replacing the learned per-buoy timescales with a shared timescale results in the largest increase in Mean AoII. 
\textcolor{black}{This suggests that the per-buoy rate learner provides most of the benefit over the shared-timescale approach.} The weather-aware perception model improves performance under fog and night conditions. Spatial belief propagation has a comparatively smaller effect, likely because neighboring buoy detections collected while traveling already provide partial information about nearby buoys. Since $\beta_w=1$ in clear conditions, the clear weather No-Weather results are likely due to single trial variability.

The low-heterogeneity field shows the opposite behavior. Removing the adaptive components decreases Mean AoII, reinforcing the low-heterogeneity results in Section~V-A.

\begin{table}[t]
\caption{\textbf{Secondary performance metrics on high-heterogeneity fields ($\mathrm{CV}(\lambda)\ge0.9$). Lower values are better.}}
\vspace{-3mm}
\label{tab:secondary}
\centering
\tiny
\setlength{\tabcolsep}{3.5pt}
\renewcommand{\arraystretch}{1.05}

\begin{tabular}{lccccc}
\toprule
Planner & Mean & Peak & P95 & Mis. & Dist. (km) \\
\midrule
Fixed Tour         & 0.043 & 0.83 & 0.406 & 0.119 & 17.40 \\
Greedy-AoI         & 0.046 & \textbf{0.72} & 0.405 & 0.136 & 17.51 \\
AoII-GP (Shared)   & 0.046 & 0.96          & 0.381 & 0.127 & 17.58 \\
\textbf{AoII-GP (Per-Buoy)}
                   & \textbf{0.034} & 0.99 & \textbf{0.316} & \textbf{0.108} & \textbf{16.16} \\
\bottomrule
\end{tabular}
\vspace{-1mm}
\end{table}

\begin{table}[t]
\caption{\textbf{Ablation results.} Positive values indicate increased normalized Mean AoII relative to our planner after removing each component.}
\vspace{-3mm}
\label{tab:ablation}
\centering
\tiny
\begin{tabular}{cccccc}
\toprule
Seed & Weather & Shared & No GP & No Weather \\
\midrule
45 & Clear & -26\% & -14\% & +0\% \\
   & Fog   & -15\% & -6\% & +4\% \\
   & Night & -4\% & +11\% & -2\% \\
\midrule
44 & Clear & +15\% & +3\% & -7\% \\
   & Fog   & +43\% & +0\% & +26\% \\
   & Night & +38\% & +9\% & +13\% \\
\midrule
49 & Clear & +30\% & +11\% & +31\% \\
   & Fog   & +43\% & -7\% & +9\% \\
   & Night & +53\% & -4\% & +41\% \\
\bottomrule
\end{tabular}
\vspace{-7mm}
\end{table}

\vspace{-1mm}
\subsection{The Clustered Field }
Section V-A showed that the benefit of adaptive monitoring generally increases with target-rate heterogeneity. The clustered field provides a notable exception. Despite having a relatively high $\mathrm{CV}(\lambda)=0.80$, our planner performs $42\%$ worse than the Fixed Tour baseline (Mean AoII $0.142$ vs.\ $0.100$), providing a boundary case for when adaptive monitoring is beneficial.

\begin{figure}[t]
    \centering
    \includegraphics[width=0.7\columnwidth]{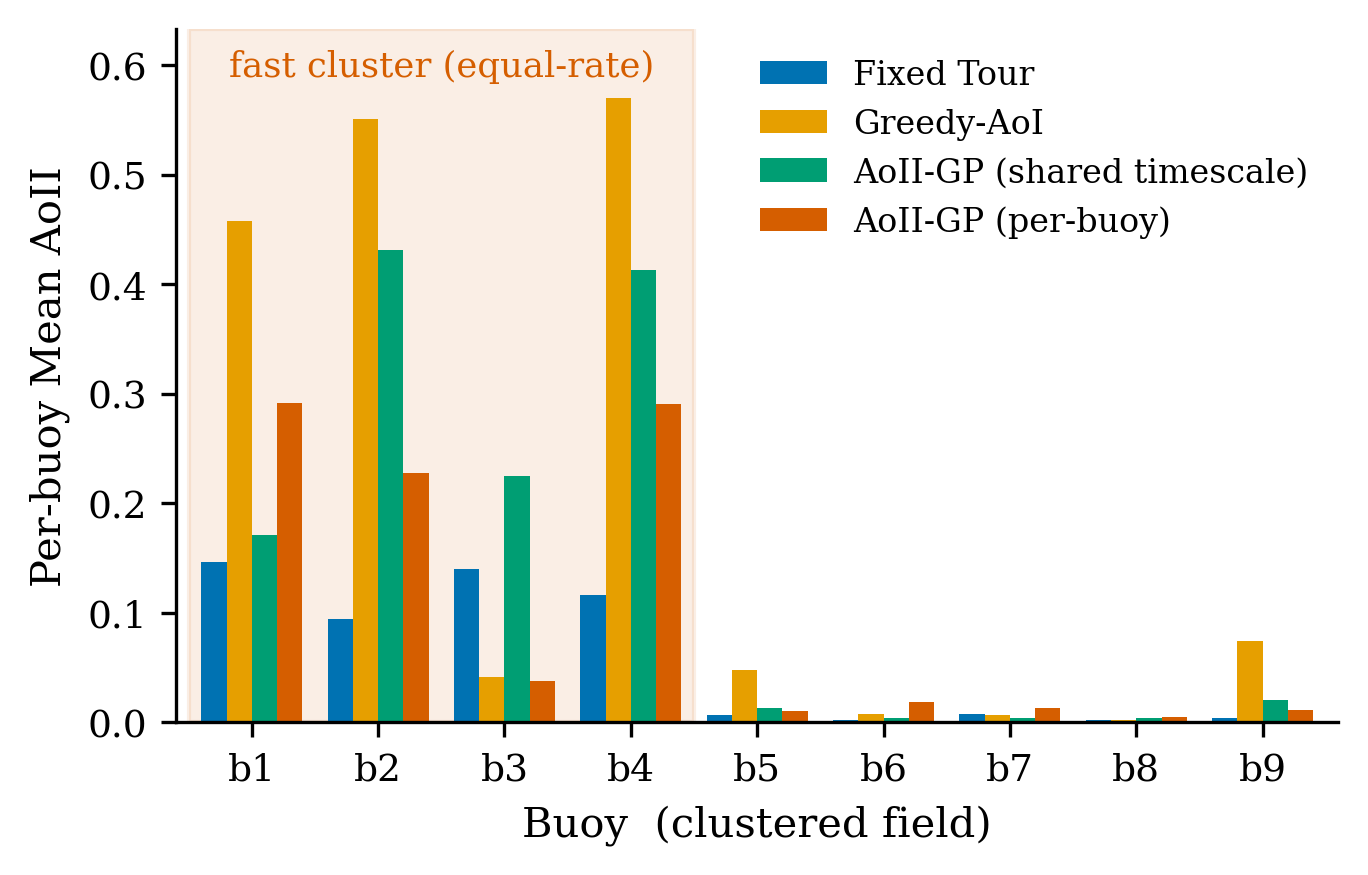}
    \vspace{-4mm}
    \caption{\textbf{Per-buoy Mean AoII on the clustered field (seed~54).} Most of the monitoring cost is concentrated in the equal-rate fast cluster (b1-b4).}
    \label{fig:clustered}
    \vspace{-6mm}
\end{figure}

Figure~\ref{fig:clustered} explains this behavior. The rapidly changing buoys are located within a single spatial cluster, while the remaining buoys change very slowly. The fast changing buoys in this cluster evolve at similar rates, so no buoy is consistently more urgent than another, making it difficult to improve upon a balanced periodic revisit schedule. The Fixed Tour naturally maintains this balanced schedule. In contrast, our planner applies adaptive prioritization, but small differences in the estimated change rates of the nearly identically fast cluster buoys lead to an uneven revisit distribution. Since this cluster accounts for almost all of the total Mean AoII, this imbalance increases the overall monitoring cost. 

The Mean AoII increases from $0.100$ (Fixed Tour) to $0.123$ (Greedy-AoI), $0.138$ (Shared-Timescale), and $0.142$ (Proposed). This indicates that this behavior is inherent to this field rather than a characteristic specific to our proposed method. This also clarifies the scope of the heterogeneity result. Although the clustered field has a relatively high overall $\mathrm{CV}(\lambda)$, the buoys that account for almost all of the monitoring costs have nearly identical change rates. This suggests that the benefit of adaptive monitoring depends on the heterogeneity of the buoys that dominate the monitoring cost rather than the overall field heterogeneity.

\vspace{-2mm}
\section{Conclusions, Discussion and Limitations}
\vspace{-1mm}
This paper presented an AoII-based persistent monitoring planner for unmanned surface vehicles operating in dynamic maritime environments. The results show that the benefit of adaptive monitoring depends strongly on temporal heterogeneity, providing little advantage in nearly homogeneous environments but increasingly outperforming non-adaptive planners as target-rate heterogeneity increases. 
The clustered-field boundary case further suggests that adaptive monitoring is most effective when the targets that dominate the monitoring cost also exhibit heterogeneous temporal dynamics.

One limitation of our comparison with the Shared-Timescale planner is that the two planners differ in more than how they represent target dynamics. The Shared-Timescale planner estimates a single adaptive monitoring timescale, whereas the per-buoy planner estimates an independent change rate for each buoy. An estimator-matched shared-timescale baseline is left for future work.

Each (planner, field, weather) configuration was evaluated with a single trial because each run required 7-12 hours. As discussed in Section~IV-F, repeated runs showed a median variation of $6$\% and a maximum of $28$\%. Because this variation can affect some individual comparisons, our conclusions are based on the performance pattern across different levels of temporal heterogeneity. A fully replicated evaluation is left for future work.

Future work will also develop a higher performance planning and control framework to enable operation under more realistic maritime conditions, including waves, currents, and wind disturbances, as well as future extensions to multi-USV coordination.


\addtolength{\textheight}{-12cm}   

\bibliographystyle{IEEEtran}
\bibliography{references.bib}
\end{document}